\documentclass{IEEEoj}
\usepackage{cite}
\usepackage{amsmath,amssymb,amsfonts}
\usepackage{algorithmic}
\usepackage{graphicx,color}
\usepackage{textcomp}
\usepackage{multirow}
\usepackage{lipsum}
\usepackage[ruled,vlined]{algorithm2e}
\usepackage{booktabs}
\usepackage{arydshln}
\usepackage{xcolor}
\usepackage{hyperref}
\usepackage{cleveref}

\graphicspath{{./Figures/}}
\def\BibTeX{{\rm B\kern-.05em{\sc i\kern-.025em b}\kern-.08em
    T\kern-.1667em\lower.7ex\hbox{E}\kern-.125emX}}
\AtBeginDocument{\definecolor{ojcolor}{cmyk}{0.93,0.59,0.15,0.02}}
\def\OJlogo{\vspace{-14pt}\includegraphics[height=28pt]{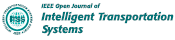}}
\begin{document}


\newcommand{\name}{Multi-BF}
\newcommand{\CG}[1]{\textcolor{black}{#1}}

\title{%
    \parbox{\textwidth}{%
        \normalfont\footnotesize
        \raggedright
        \copyright~2026 IEEE. Personal use of this material is permitted. Permission from IEEE must be obtained for all other uses, in any 
        
        current or future media, including reprinting/republishing this material for advertising or promotional purposes, creating new
        
        collective works, for resale or redistribution to servers or lists, or reuse of any copyrighted component of this work in other 
        
        works.

        \vspace{0.5em}

        \textit{Submitted to IEEE Open Journal of Intelligent
        Transportation Systems. Currently under peer review.}
    }\\[1.5em]
    \name: Multi-candidate Beyond-View Vectorized Map Generation
}


\author{CLARA GOMEZ\authorrefmark{1}, ALBERTO JAENAL\authorrefmark{2}, AND JORGE VILLAGRA\authorrefmark{1}(MEMBER, IEEE)}
\affil{Centre for Automation and Robotics, CSIC-UPM, Spain.}
\affil{Aragon Institute for Engineering Research (I3A), University of Zaragoza, Spain.}
\corresp{CORRESPONDING AUTHOR: Clara Gómez (e-mail: clara.gomez@csic.es).}
\authornote{This work was primarily funded by the European Union’s Horizon Europe MSCA-2022-COFUND-01 under the MSCA Grant 101126626. Additional support was provided by the MCIN/AEI/10.13039/501100011033 through the TRUEMAP project under Grant PID2024-162517OB-I00, also by MICIU/AEI/10.13039/501100011033 and the FSE+ under Grant JDC2024-055088-I, and by the Aragon Government via project
T45\_26R.}

\begin{abstract}
Safe navigation for autonomous driving requires High Definition (HD) maps, representations of the environment that demand high human and data costs during their creation, maintenance and scalability. Recently, learning-based methods provide a less computationally expensive alternative, generating accurate maps through onboard sensor measurements. However, their predictions are restricted to the range of view of the platform, hindering long-range planning. 
We present \name, an autoregressive encoder–decoder framework 
that extends observed vectorized maps beyond the sensor field of view by predicting plausible lane continuations.
Our framework first encodes the geometry of the in-view map and then predicts the structure of the lanes beyond the line of sight in several autoregressive decoding steps. The decoder consists in three heads that generate multiple confidence-aware candidates, efficiently dealing with structural uncertainty. 
Extensive experimentation on vectorized maps from real driving data show that \name~substantially outperforms a classical baseline and its predecessor, BeyondFormer \cite{beyondformer}. Further evaluation showcases generalization to unseen geographical domains and robustness to multiple sources of noise, highlighting the potential of \name~for robust beyond-view vectorized mapping. Code is available at \url{https://git-autopia.car.upm-csic.es/multi-bf}.
\end{abstract}



\maketitle

\section{Introduction}
\label{sec:introduction}

Autonomous vehicles rely heavily on High-Definition (HD) maps \cite{seif2016autonomous} to obtain accurate, vectorized representations of spatial elements like lanes and pedestrian crossings. By offering rich geometric and topological priors, HD maps have become a widely adopted mapping solution enabling safe and reliable operation for commercial autonomous vehicles \cite{elghazaly2023high, poggenhans2018lanelet2}. Despite their utility, constructing and maintaining traditional HD maps remains a major bottleneck. It depends on dedicated surveying fleets, expensive human-in-the-loop annotations, and high maintenance and data costs to continuously update dynamic road environments \cite{tang2023high, zheng2023high, zhou2022lane}. These requirements make HD maps difficult to scale to large environments and long time horizons \cite{elghazaly2023high}.


Learning-based methods have recently emerged to reduce the dependence on offline map creation 
by constructing online vectorized HD maps around the vehicle using onboard sensors \cite{li2022hdmapnet, luo2024augmenting}. However, these approaches are inherently limited by the sensor range and occlusions, failing to provide map information beyond the observable region \cite{yuan2024streammapnet, bao2023review}. To overcome these range limitations without relying on costly global HD maps, 
BeyondFormer~\cite{beyondformer} proposed the beyond-view map generation problem,
which aims to predict vectorized road structures beyond the sensor field of view using the in-view map observations. While this initial attempt demonstrated its feasibility in controlled, simplified scenarios, the generation of accurate and scalable beyond-view maps in more realistic settings remains an open challenge.

\begin{figure}
    \centering
    \includegraphics[width=\columnwidth]{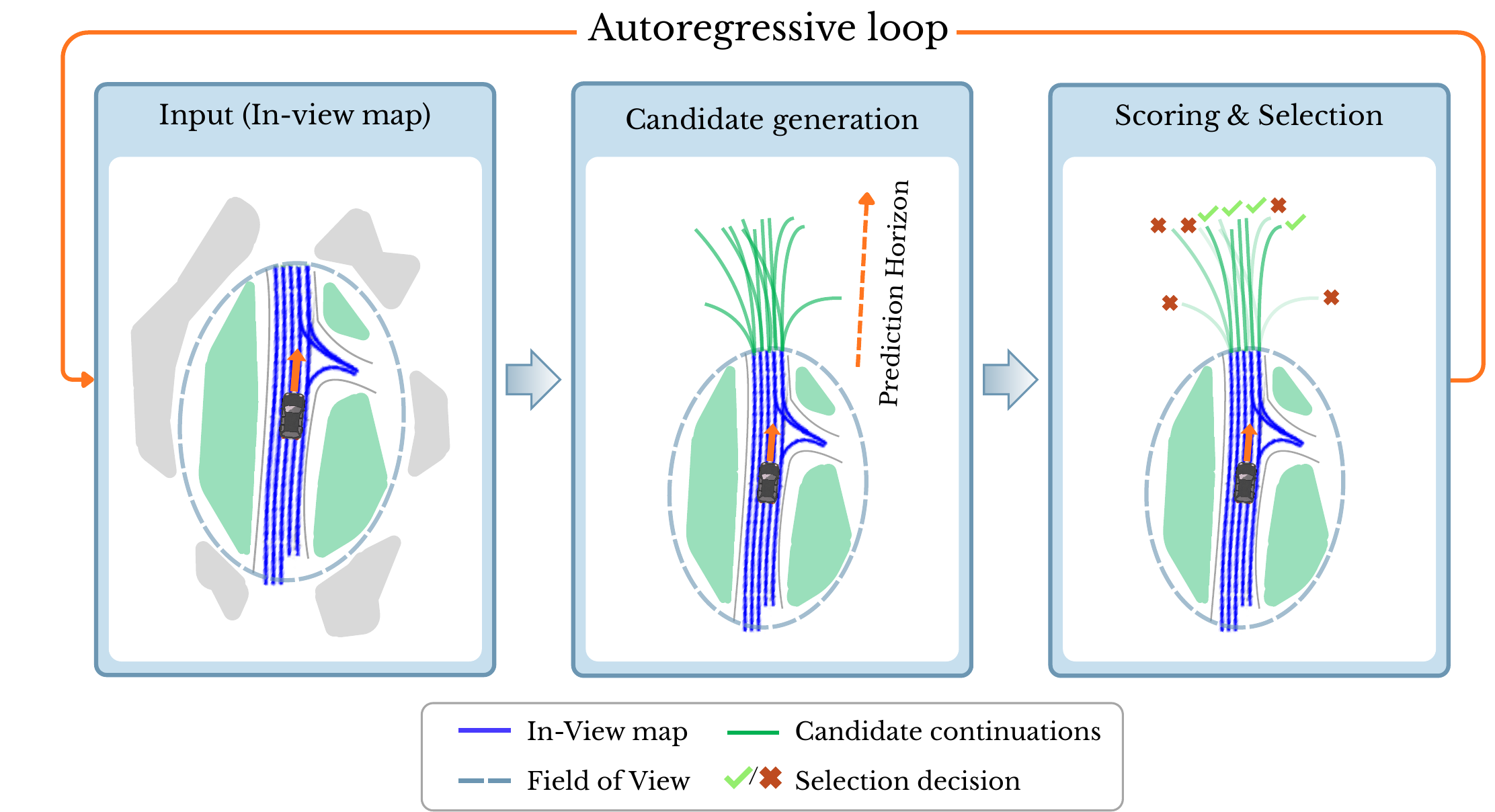}
    \caption{Given vectorized in-view maps of the observed region, \name~generates candidate continuations and selects the most plausible ones autoregressively.}
    \label{fig:intro}
\end{figure}




In this work, we present \name, a \textbf{Multi}-candidate \textbf{B}eyond-view trans\textbf{F}ormer, that advances the state of the art in beyond-view vectorized map generation.
Built upon an autoregressive encoder-decoder paradigm, \name~features a hierarchical context encoder based on B\'ezier curves paired with a multi-head map decoder that generates confidence-aware map candidates.
We explicitly define geometric continuity over extended horizons by anchoring the predicted lane candidate on the preceding lane endpoint.
To handle spatial uncertainty in unobserved regions and lane splits and merges, we generate multiple candidate continuations at each step which are then pruned according to learned confidences, as shown in Fig.~\ref{fig:intro}.

\name~is trained on map samples extracted from 3DHD CityScenes Dataset \cite{plachetka20223dhd} and evaluated on 3DHD CityScenes Dataset and nuScenes Dataset \cite{caesar2020nuscenes}. Extensive quantitative evaluations confirm that our approach substantially improves generation accuracy over preliminary baselines. To assess the practical potential of beyond-view vectorized mapping, we evaluate robustness against noisy in-view inputs and extend prediction capabilities to highly complex road topologies. 



To summarize, our contributions are:
\begin{itemize}
\item We advance beyond-view vectorized map generation towards a functional prediction model, demonstrating accurate map continuation beyond the vehicle's observed area.

\item We present an autoregressive encoder-decoder architecture with a multi-head decoding mechanism that explicitly models structural uncertainty by producing confidence-aware map candidates.

\item We extend our previous beyond-view map dataset from constrained, simplified samples to complex road geometries and publicly release the resulting dataset. 

\item We demonstrate that our framework maintains stable and accurate map continuations even under significant noise, artifacts, or incomplete observations.

\item We evaluate \name~on a new dataset with unseen geographical domains, proving that our approach generalizes beyond its training distribution.
\end{itemize}

\section{Related work}
\label{sec:relatedwork}

Current learning-based approaches for autonomous driving reconstruct and forecast different aspects of the driving environment directly from sensor observations and structural priors, thereby reducing the dependence on offline maps. These works can be broadly categorized into in-view vectorized map reconstruction, and beyond-view scene forecasting and world model generation.

\subsection{In-view HD map reconstruction} 

Most prior literature on HD map generation focuses on in-view map prediction, wherein deep-learning architectures transform on-board sensor readings (mainly camera images and LiDAR point clouds) into vectorized Bird's-Eye View (BEV) representations \cite{li2022hdmapnet, qiao2023end, liu2023vectormapnet, liao2025maptrv2}. By encoding the surrounding environment as a vectorized BEV, the resulting representation remains compact, memory-efficient, sensor-agnostic and invariant to viewpoint, supporting consistent environment modeling. HDMapNet \cite{li2022hdmapnet} pioneers learning-based BEV map construction, though they generate intermediate rasterized representations, which introduce significant computation overhead and additional noise before extracting vectors. VectorMapNet \cite{liu2023vectormapnet} addresses this limitation by proposing an end-to-end framework to directly produce vectorized in-view maps.

To mitigate perceptual noise and degraded accuracy at longer ranges, recent approaches incorporate Standard-Definition (SD) maps as structural prior, along with the sensor readings \cite{luo2024augmenting, jiang2024p, monninger2025navmapfusion, sun2025mind}. SMERF \cite{luo2024augmenting} encodes SD maps into a transformer structure prior that gets cross-attended with visual features during BEV decoding to reconstruct the in-view map. P-MapNet \cite{jiang2024p} and StreamMapNet \cite{yuan2024streammapnet} acknowledge that conventional forward-view predictions are bounded in perception distance and demonstrate the benefit of incorporating long-range priors. StreamMapNet leverages temporal memory buffers to maintain sequence continuity, while P-MapNet employs targeted SD and HD encoders to assist the decoding stage. Similarly, AMap \cite{li2025amap} presents a teacher-student distillation strategy where the teacher leverages privileged future frame visibility, imparting lookahead capabilities to the student. Although the student model does not predict into the future, it benefits from ahead-looking capabilities. Expanding beyond single-frame perception, MapMergeLLM \cite{li2026fragments} leverages Large Language Models to auto-regressively merge noisy, fragmented in-view submaps into a spatially consistent vectorized map. Despite the advances, these methods remain strictly bounded to the observable field of view (FoV), slightly extending the effective range of local perception rather than generating road network topologies beyond the sensor horizon.

\subsection{Beyond-view scene forecasting and world model generation}

Future scene evolution in autonomous driving has traditionally been modeled through trajectory prediction for dynamic agents \cite{zhang2024edge} and generative world models for future sensor observations \cite{rowe2025scenario}. Visual world models attempt dense pixel- or voxel-level forecasting across temporal horizons \cite{zheng2024occworld, yang2025geniedrive, yang2025driving, zhang2025epona, li2026far}. However, these works do not explicitly model vectorized road geometry and topology beyond the observed region and pixel-space forecasting incurs massive computational overhead, making direct downstream vectorization unfeasible. To mitigate pixel-level computational overhead, recent paradigms explore alternative feature representations. DF3 \cite{chen2026df} forecasts future panoptic feature representations directly bypassing pixel-level computation, while WorldVLM \cite{englmeier2026worldvlm} integrates world model forecasting with Large Vision-Language Models for high-level spatial reasoning.

Addressing the gap between local in-view vectorized maps and dense generative forecasting, our preliminary work, BeyondFormer \cite{beyondformer}, establishes the first framework dedicated to beyond-view vectorized map generation for autonomous driving. Although technical inspiration can be drawn from visual world models and long-range perception priors for in-view maps, BeyondFormer is the first to explicitly formulate and evaluate the task of directly generating structured vectorized road geometries beyond the vehicle's sensor horizon. \name~substantially advances BeyondFormer from an initial proof-of-concept into a robust and generalizable framework.



\section{Problem formulation}


%

Formally, the problem of beyond-view vectorized map generation \cite{beyondformer} consists of predicting the road structure beyond the field of view of the vehicle sensors using the observed surroundings. 
Given an \textit{in-view} map of radius $R$ around the vehicle, it aims to extend the map horizon by predicting plausible lane continuations in the driving direction, up to a distance $D$ in the \textit{beyond-view} region.

\textbf{Map representation.}
We employ vectorized map elements to represent the road layout, where each instance corresponds to a segment of a lane centerline. 
Similarly to~\cite{qiao2023end, blayney2024bezier, kalfaoglu2025topobda, deaconu2026topocurve}, we represent the vectorized segments through cubic B\'ezier curves, since they provide a compact, fixed-dimensional representation that eases processing while preserving centerline geometry.
Each curve is composed of four control points, $\mathcal{B} = \{\mathbf{p}_i\}_{i=0}^{3}, \mathbf{p}_i \in \mathbb{R}^2$ where the first and the last are respectively the start and end points. Through the intermediate control points, curves up to two inflection points can be represented. This formulation allows to model lanes as a segment concatenation, where the starting point of segment $j$ coincides with the endpoint of the preceding one ${\mathbf{p}_0^j=\mathbf{p}_3^{j-1}}$.

\textbf{Map construction.}
In practice, the in-view vectorized map would be constructed from the vehicle sensor observations through a online vectorized HD map algorithm~\cite{liao2025maptrv2, luo2024augmenting}, which then would be fed to the beyond-view map predictor.
However, to focus on the prediction task, in this work we construct the vectorized maps using ground-truth (GT) data.

\begin{figure}
    \centering
    \includegraphics[width=\columnwidth]{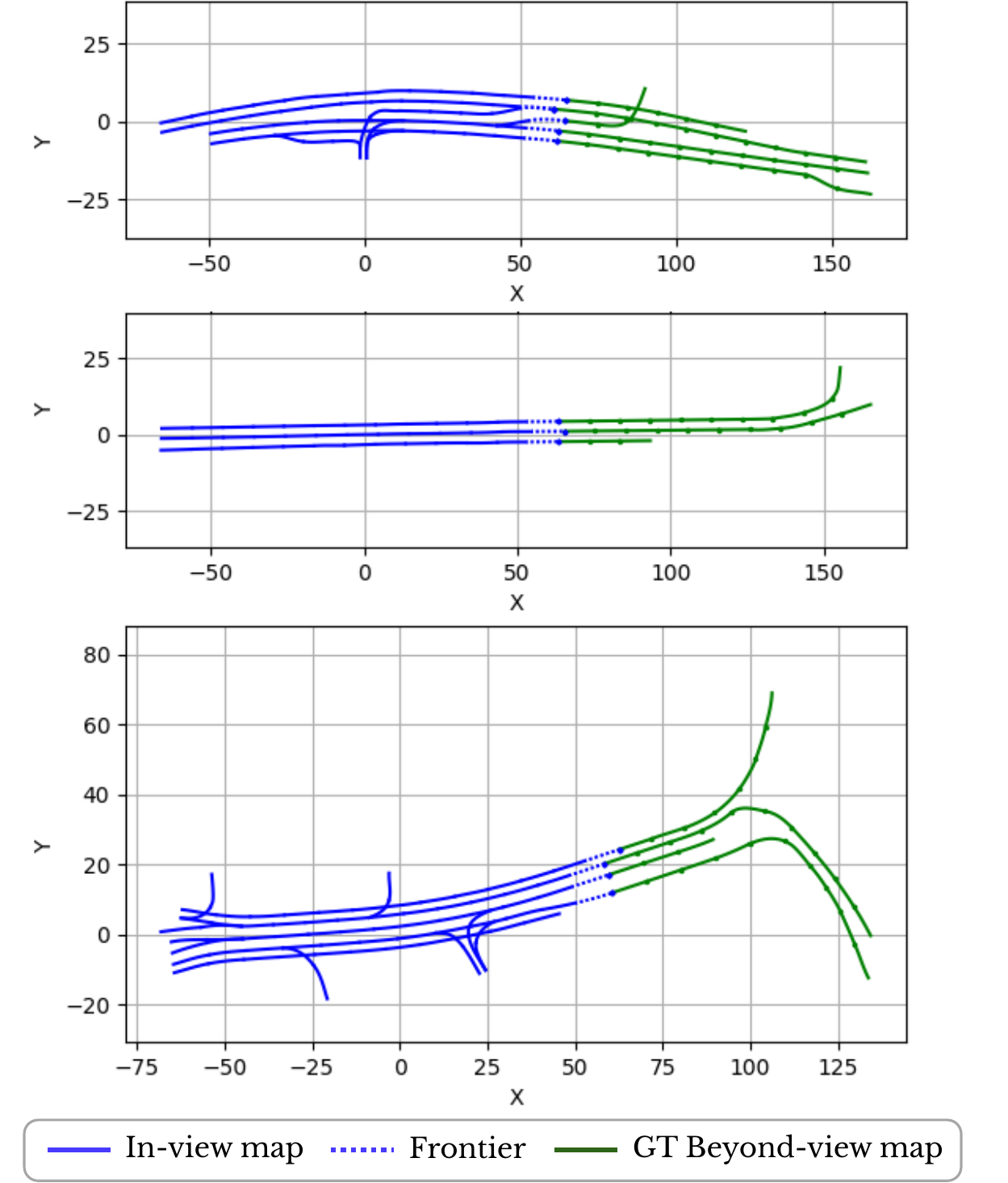}
    \caption{Examples of processed data samples comprising the in-view input map (blue), the frontier lanes (dashed blue) and the GT beyond-view map used for supervision.}
    \label{fig:samples}
\end{figure}

Each data sample is defined with respect to a global UTM coordinate associated with the vehicle position, which serves as the origin for extracting vectorized lane centerlines as B\'ezier curves. 
Contiguous segments are linked as connected chains, so when multiple segments match the same endpoint, the chain branches into multiple possible continuations.
Thus, we process each sample to extract three main components (see Fig.~\ref{fig:samples}). First, the \textit{in-view map} $\mathcal{M}$, composed by those segments within $R$ of the vehicle position. Such segments are typically organized into 4 to 10 connected chains. Secondly, the \textit{frontier} $\mathcal{F}$, which contains the last in-view segments of each in-view chain in the direction of travel, as they constitute the frontier between the observed and unknown maps (consequently, $\mathcal{F} \subset \mathcal{M}$).
The last component, only used for supervision as ground-truth, is the \textit{beyond-view map} $\mathcal{G}$, which comprises those segments in the range $[R, R+D]$ in the travel direction, forming chains that extend each frontier segment beyond the sensor horizon.

\section{Method}
\label{sec:method}

\begin{figure*}[!ht]
    \centering
    \includegraphics[width=\linewidth]{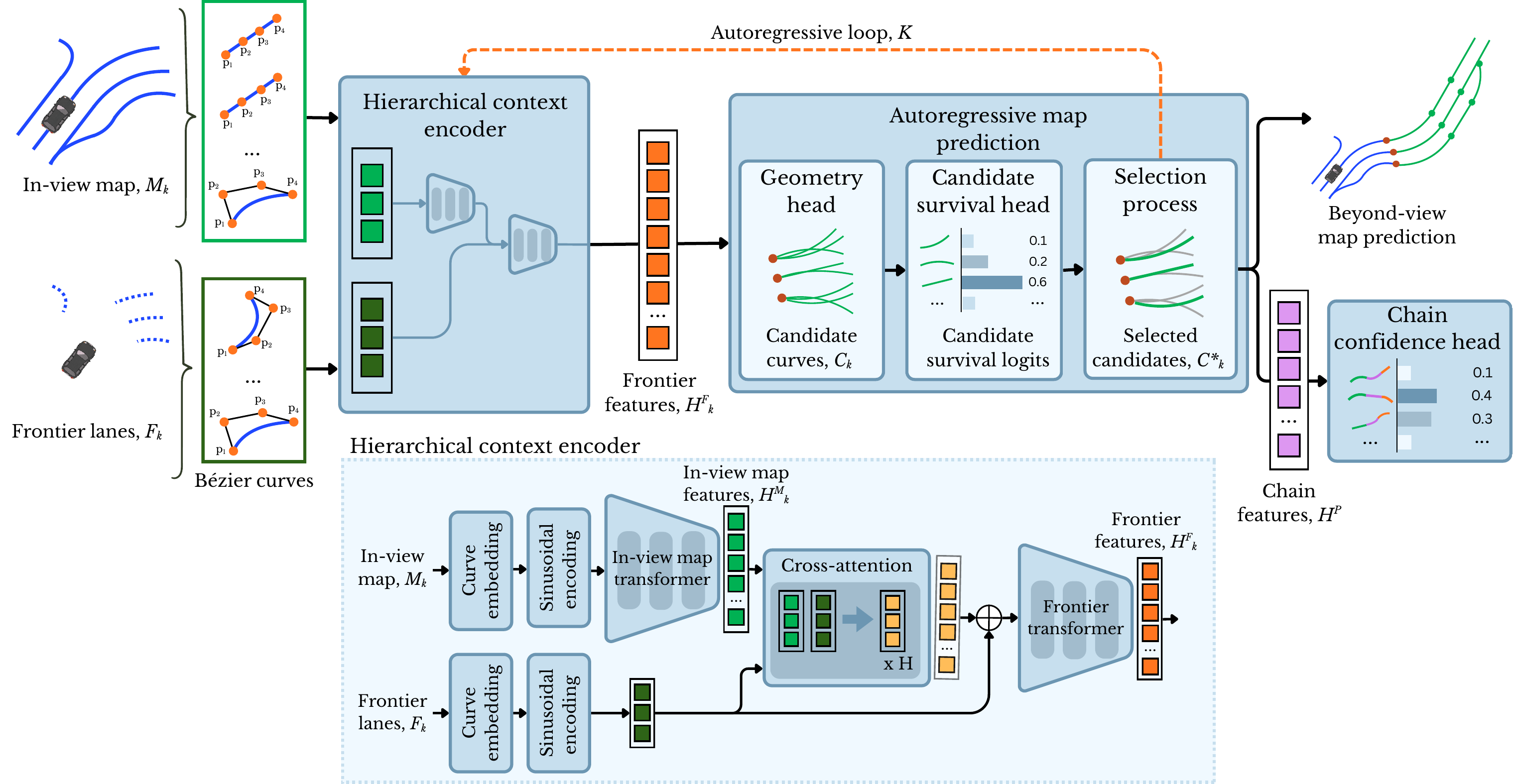}
    \caption{Architecture of \name. \name~adopts an encoder-decoder paradigm in which the hierarchical context encoder processes the two inputs to the model (in-view map and frontier lanes). The map decoder comprises two autoregressive heads, a selection process and a global head on the complete generated chains.}
    \label{fig:method}
\end{figure*}

In this section, we present the beyond-view lane predictor \name, describing its encoder, its decoder, the optimal matching used during training and the loss functions.

\name~follows an autoregressive encoder-decoder paradigm. In each autoregressive step $k$, the model first encodes the global context of the current map $\mathcal{M}_k$, conditioned on the current frontier $\mathcal{F}_k$\footnote{Note that the map and frontier fo the first autoencoder step, $k=0$, are the ground-truth inputs $\mathcal{M}_0=\mathcal{M}$ and $\mathcal{F}_0=\mathcal{F}$.} to obtain contextualized frontier features~$H_k^\mathcal{F}$. The model then decodes these features to generate multiple candidate lane continuations $\mathcal{C}_k$, which are progressively filtered by the Candidate survival head. The surviving candidates ${\mathcal{C}}^{*}_k$ are finally used to update the next step input $\mathcal{M}_{k+1} = \mathcal{M}_k \cup {\mathcal{C}}^{*}_k$ and $\mathcal{F}_{k+1} =  {\mathcal{C}}^{*}_k$. The autoencoder steps are repeated until segments reach $D$. Then, all the surviving elements are concatenated according to their parent-child relationships to form complete chains. A final confidence head assigns a probability to each resulting chain hypotheses. The complete pipeline is shown in Fig.~\ref{fig:method}.

\subsection{Hierarchical context encoder}

The Hierarchical context encoder consists of two transformer-based components: an \textit{In-view map transformer}, which encodes the global context of the observed map, and a \textit{Frontier transformer}, which conditions this representation on the frontier lanes. The structure of the encoder is depicted in the bottom of Fig.~\ref{fig:method}.

The B\'ezier curves in the current map $\mathcal{M}_k$ are first projected into a common feature space through an MLP of size $d_{\mathrm{model}}$, and then processed by a sinusoidal encoding that maps the geometric relation between individual B\'ezier curves. The In-view map transformer, composed by $N_e$ blocks and $N_H$ heads, processes the curve embeddings to generate  the features $H_k^\mathcal{M}$, which encode the geometric structure of the current map.

The frontier lanes $\mathcal{F}_k$ define the locations from which further map extensions can be generated. We therefore condition $H_k^\mathcal{M}$ based on their representations, before performing the decoding phase. The segments of the current frontier $\mathcal{F}_k$ are first projected and processed by the same sinusoidal encoder than the map elements. Then, they interact with the map features through a cross-attention process of $N_H$ heads. The resulting cross-attended representations, together with the frontier embeddings, are then processed by the Frontier transformer, with $N_e$ blocks and $N_H$ heads, which results in the contextualized frontier features $H_k^\mathcal{F}$. These features provide a representation of the map boundary while retaining information inherited from the global map context.


\subsection{Multi-head map decoder}

The Multi-head map decoder consists of two autoregressive heads and one global head. The two autoregressive heads are the \textit{Geometry head}, which predicts the B\'ezier geometry of the lane continuation candidates, and the \textit{Candidate survival head}, which generates a probability of survival for each lane continuation candidate. The contextualized frontier features, $H_k^\mathcal{F}$, serve as input for both autoregressive heads. The global head is the \textit{Chain confidence head}, that generates a score for each complete map continuation (chain) after the defined autoregressive steps.

\subsubsection{Geometry head}


The Geometry head is a lightweight MLP decoder that predicts the geometric elements of the candidate B\'ezier curves. For each frontier segment $f$ at step $k$, the decoder predicts $\mathcal{Q}$ candidate curves each with four 2D control points, parameterized by an anchor and three displacement vectors $\Delta\mathbf{p} \in \mathbb{R}^2$. To ensure connected chains, the anchor point for the candidate $q$ at time $k$ is fixed to the endpoint of its corresponding frontier segment $f$ at time $k-1$, as ${\mathbf{p}^{q,f,k}_0 = \mathbf{p}^{f, k-1}_3}$. Such point serves as a fixed spatial anchor for the remaining control points:

\begin{equation}
    \mathbf{p}^{q,f,k}_j
    =
    \mathbf{p}^{q,f,k}_0
    +
    \Delta\mathbf{p}^{q,f,k}_j,
    \qquad
    j = 1,2,3.
\end{equation}

In order to deal with lane splits, the model generates $\mathcal{Q}$ candidate curve continuations for each active frontier element at each autoregressive decoding step $k$.  The candidate continuation set at autoregressive step $k$ is then
defined as

\begin{equation}
    \mathcal{C}_k
    =
    \left\{
        \mathcal{B}^{q,f,k}
        \;\middle|\;
        f \in F_k,\;
        q = 1,\ldots,Q
    \right\},
\label{eq}
\end{equation}
where $\mathcal{B}^{q,f,k}= \{\mathbf{p}^{q,f,k}_j\}_{j=0}^{3}$ is the B\'ezier curve  for the $q$-th candidate continuation of the $f$-th frontier element in $\mathcal{F}_k$.

\subsubsection{Candidate survival head and Selection process}

Since not all predicted $Q$ continuations from the Geometry head correspond to valid or plausible extensions of the map and unrestricted branching increases the chain number exponentially, we employ a dedicated Candidate survival head that estimates a survival logit for each candidate continuation, determining which ones are pruned. The set of selected candidates at $k$ is denoted $\mathcal{C}_k^{*}$.

The survival head consists of a lightweight MLP decoder that produces a survival logit $\ell$ for each candidate continuation.  The logit for the candidate $q$ continuing the frontier $f$ at step $k$ is denoted as $\ell_q^{f,k}$ and is used to rank candidates in the selection process. 
We force to retain at most $N_{\max}$ candidates during candidate selection. 

At the first step $k=0$, we explicitly preserve at least one continuation for every frontier, by selecting the highest-scoring candidate $q^{*}$ for the frontier $f$:
\begin{equation}
    q_{f,0}^{*}
    =
    \underset{q\in\{1,\ldots,Q\}}{\arg\max}
    \;\ell^{f,0}_q.
    \label{eq:best_initial_child}
\end{equation}
The remaining available slots are filled using the following highest-scoring candidates from the corresponding candidate pool, excluding those already selected. 

After each autoregressive step, the filtered candidates become the frontiers, so we retain their scores for continuations.
%
%
The score $s$ of a frontier $f$ is initialized with the candidate survival logit as $s^{f,0}=\ell^{f,0}_{q^*}$, being $q^*$ its candidate index in the previous step. At subsequent steps, the score of each candidate continuation is computed by adding its survival logit to the accumulated score of its parent frontier $f$, as


\begin{equation}
    s^{f,k}_{q}
    =
    s^{f,k-1}
    +
    \ell^{f,k}_{q}.
    \label{eq:candidate_score}
\end{equation} 

%

This accumulation allows candidate selection to account for the survival likelihood along the entire autoregressive chain. Accordingly, at subsequent steps, $k > 0$, we select the $N_{\mathrm{max}}$ highest-scoring
candidates directly from the corresponding candidate pool with no per-frontier continuation restriction:


\begin{equation}
    q_{f,k}^{*}
    =
    \underset{q}{\operatorname{TopK}_{N_{\mathrm{max}}}}
    \left(
        s^{f,k}_{q}
    \right).
    \label{eq:subsequent_selection}
\end{equation}

\subsubsection{Chain confidence head}

After the autoregressive generation process is complete, the surviving continuation elements $\mathcal{C}_k^*$ are concatenated according to their
parent-child relationships to form complete continuation chains. We denote
the resulting set of chains by $\mathcal{P}$, with $\mathcal{P}_i$
representing the $i$-th generated chain. The feature representations of the surviving elements in the chain $\mathcal{P}_i$ are aggregated over the decoding steps to form the chain-level feature representation $H_i^\mathcal{P}$.


A separate confidence head operates at the chain level once the autoregressive generation is complete. The resulting chain-level feature representation is passed through a lightweight Chain confidence head that estimates the confidence $c_i = \sigma(\text{MLP}(H_i^\mathcal{P}))$ for each generated chain, implemented as a two-layer MLP followed by a sigmoid. Such confidence is used during inference to filter out chains whose predicted confidence is below a given threshold $\theta$. 


\subsection{Optimal matching}

During training, we need to establish correspondences between the predicted continuation chains $\mathcal{P}$ and the ground-truth ones $\mathcal{G}$.
Since each set may contain a different number of chains, we may need to leave some chains unmatched. Inspired by~\cite{sarlin2020superglue}, we employ a Hungarian matching strategy augmented with a dustbin assignment that accounts for non-matchable elements during matching. 
In our setting, we define the pairwise cost $C_{ij}$ between a ground-truth chain $\mathcal{G}_i$ and a predicted chain $\mathcal{P}_j$ through their geometric discrepancy and temporal mismatch. The geometric discrepancy term is the sum of the euclidean distances between the points of the individual segments $\mathcal{B}^\mathcal{G}_i = \{\mathbf{p}^{\mathcal{G},i}_l\}_{l=0}^{3}$ and $\mathcal{B}^\mathcal{P}_j = \{\mathbf{p}^{\mathcal{P},j}_l\}_{l=0}^{3}$ at every step $k$. As geometric agreement alone does not account for differences in temporal extent, we introduce a temporal mismatch term as a penalty for steps at which only one of the two chains is present. The resulting pairwise cost $C_{ij}$ is:


\begin{equation}
C_{ij}
=
\underbrace{
\sum_{k=0}^{K}
\sum_{l=0}^{3}
\left\|
\mathbf{p}^{\mathcal{G},i,k}_l - \mathbf{p}^{\mathcal{P},j,k}_l
\right\|_2^2
}_{\text{geometric discrepancy}}
+
\underbrace{
\lambda_{\mathrm{miss}}
\left|
\mathcal{K}^{G}_{i}
\oplus
\mathcal{K}^{P}_{j}
\right|
}_{\text{temporal mismatch}}.
\end{equation}


where $\lambda_{\mathrm{miss}}$ is the penalty for a temporal absence; $\mathcal{K}^{\mathcal{G}}_{i}$ and $\mathcal{K}^{\mathcal{P}}_{i}$ are the set of steps $k$ for which the ground-truth and predicted chains have segments, respectively; and, $\oplus$ refers to the XOR operation over the temporal extent of the ground-truth $\mathcal{K}^{\mathcal{G}}_{i}$ and predicted $\mathcal{K}^{\mathcal{P}}_{j}$ chains (therefore, $\mathcal{K}^{\mathcal{G}}_{i} \oplus \mathcal{K}^{\mathcal{P}}_{j}$ are the steps where only one of the two chains is present).

The dustbin then identifies pairs whose matching cost is excessively high. The matching threshold $\delta$ lets the algorithm assign surplus predictions to the dustbin. Ground-truth chains are only assigned to the dustbin if no prediction chain started in the same frontier. Otherwise, the prediction chain with the lowest matching cost is selected and the corresponding pair is matched. This ensures that a prediction originating from the correct frontier remains eligible for supervision even when its predicted continuation has substantial geometric error.
%
%
The matching result is the set ${\mathcal{S} = \{ (i, j) \;\mid\; i < |{\mathcal{G}}|, j < |{\mathcal{P}}|\}}$, meaning that $\mathcal{G}_i$ and $\mathcal{P}_j$ form a correspondence.




\subsection{Loss function}

\name~is trained based on optimal point-level assignment and logit supervision. The overall loss function is the weighted sum over the three heads:

\begin{equation}
    \mathcal{L} = \lambda_{\mathrm{geom}}\mathcal{L}_{\mathrm{geom}} + \lambda_{\mathrm{surv}}\mathcal{L}_{\mathrm{surv}} + \lambda_{\mathrm{conf}}\mathcal{L}_{\mathrm{conf}}.
\end{equation} 

The Geometry head uses the matched chains $\mathcal{S}$ to regress the B\'ezier control points of each predicted lane curve with respect to its matched ground truth. To focus the optimization on geometric shape rather than control-point parametrization, both prediction and target are first resampled to arc-length-equal spacing along their B\'ezier curves before loss computation into $N_p$ points. The geometry loss $\mathcal{L}_{\mathrm{geom}}$ combines four losses:

\begin{equation}
    \mathcal{L}_{\mathrm{geom}} = \lambda_{\mathrm{vec}}\mathcal{L}_{\mathrm{vec}} + \lambda_{\mathrm{curv}}\mathcal{L}_{\mathrm{curv}} + \lambda_{\mathrm{dir}}\mathcal{L}_{\mathrm{dir}}  + \lambda_{\mathrm{tg}}\mathcal{L}_{\mathrm{tg}}.
\end{equation}

The core term, $\mathcal{L}_{\mathrm{vec}}$, is a masked Huber loss on the chain geometry. Beyond this point-wise term, additional geometric losses supervise specific chain characteristics. The curvature loss  $\mathcal{L}_{\mathrm{curv}}$ supervises the difference in logarithmic curvature between the predicted lanes and ground truth. Logarithmic curvature is used to avoid loss explosion for straight lanes. The direction loss $\mathcal{L}_{\mathrm{dir}}$ measures the angular disagreement between predicted and ground-truth chain directions using cosine similarity. Directions of chains are computed using the start-to-end vector. The tangent loss $\mathcal{L}_{\mathrm{tg}}$ supervises the curvature continuation across the junction between single B\'ezier curves. Specifically, the loss penalizes the difference in angle between the tangent vectors, which is zero if the tangents exactly align and grows with the severity of the change.




The Candidate survival head predicts a logit for each autoregressive candidate continuation in the prediction. The logit should learn whether the candidate is valid at each autoregressive time step. Its targets are produced by a forward-looking rule using $\mathcal{S}$: at each time step $k$, a predicted chain in $\mathcal{S}$ is marked as surviving if its curve lies within a threshold $\tau$ (in squared distance) of the matched ground-truth curve at $k$, reflecting whether the chain continues to track valid ground truth over time. This produces a binary matrix where $1$s refer to candidates that should survive and $0$s otherwise. The survival loss  $\mathcal{L}_{\mathrm{surv}}$ is a binary focal loss over the predicted survival logits with the focal parameters down-weighting well-classified samples so training concentrates on the harder survival decisions.


The Chain confidence head assigns a scalar confidence to each predicted chain. Its targets come directly from the matching $\mathcal{S}$: matched predictions receive $1$, unmatched predictions (assigned to the dustbin) get $0$. The loss  $\mathcal{L}_{\mathrm{conf}}$ consists of a negative log-likelihood over both matched and dustbin predictions, plus a fixed dustbin penalty proportional to the number of unmatched ground truths. The dustbin penalty is essential for our method as it ensures that every unmatched ground truth contributes a gradient that drives the model to generate a prediction for all ground truths, rather than silently ignoring them.


\section{Experimental evaluation}
\label{sec:evaluation}

In this section, we describe the experiments carried out to test our method. First, we describe the experimental setup and training details. Then, we evaluate our method in three different datasets, comparing with SoTA methods, and finally we present a thorough analysis of the components of the proposed architecture and the real-time evaluation.

\subsection{Experimental setup}

\textbf{Dataset.} We evaluate \name~in 3DHD CityScenes Dataset \cite{plachetka20223dhd}, a real-world LiDAR-based 3D dataset of driving sequences in Hamburg which provides geo-localized vectorized representations of road elements. 3DHD CityScenes Dataset contains 57510 geo-localized samples for training, 8087 for validation and 13061 for test. The samples in each partition belong to disjoint road sections. We train and evaluate our method in two configurations for our experiments: on the complete dataset\footnote{Available at \url{https://zenodo.org/records/22256829}.} and a simplified subset\footnote{Available at [pending].}. The simplified subset is the one used in~\cite{beyondformer}, which removes roundabouts or intersections and contains 3608 training, 171 validation and 104 test samples. Additionally, we included the nuScenes Dataset \cite{caesar2020nuscenes} to evaluate generalization, using 200 samples of the v1 mini set. In all configurations, we use $R=70$m as radius for the in-view and ground-truth map of each sample, consistent with the spatial extent provided by existing in-view map generation methods~\cite{monninger2025navmapfusion, sun2025mind},  and $D=100$m as ground-truth beyond-view distance.

\textbf{Hardware and training details.} Our model trains on 1 NVIDIA H200 GPU with a batch size of 1 using AdamW optimizer and an adaptative learning rate consisting in $10\%$ warm-up epochs and a cosine scheduler. Initial learning rate is set to $1 \times 10^{-4}$ and dropout to $0.1$. As samples consist of different lane numbers, we use zero padding and masking, and filtering of uninitialized lane predictions before metric computation. We train the model for 100 epochs with a generation horizon of $K = 10$ steps, and the following hyperparameters: $N_H = 8$, $N_e = 6$, $d_{\mathrm{model}} = 256$, $N_{\mathrm{max}} = 20$, $\delta = 10$, $\lambda_{\mathrm{miss}} = 5$, $\tau = 10^{-4}$ and  $\theta = 0.95$. The dimension of the geometry encoder MLP is $[d_{\mathrm{model}}, d_{\mathrm{model}}, 120]$ where the last dimension refers to the maximum number of candidates ($N_{\mathrm{max}}$) times the number of points to generate per lane (3, for the last 3 control points) times the number of coordinates (2, as we consider 2D points). The dimension of the candidate survival decoder is $[d_{\mathrm{model}}, d_{\mathrm{model}}/2, N_{\mathrm{max}}]$, and the dimension of the chain confidence decoder is $[d_{\mathrm{model}}, d_{\mathrm{model}}/2, 1]$. The hyperparameters for loss calculation are: $N_p = 100$, \CG{$\lambda_{\mathrm{geom}} = 1$, $\lambda_{\mathrm{surv}} = 10$, $\lambda_{\mathrm{conf}} = 1$, $\lambda_{\mathrm{vec}} = 1$, $\lambda_{\mathrm{curv}} = 100$, $\lambda_{\mathrm{dir}} = 10$,  and $\lambda_{\mathrm{tg}} = 100$. } In total, \name~comprises $\sim 9.94M$ learnable parameters.


\textbf{Metrics.} We evaluate the geometric accuracy of the predicted lanes using Root Mean Square Error (RMSE), Chamfer Distance (CD), and Fr\'echet Distance (FD), computed between the predicted and ground-truth B\'ezier curves, both discretized by sampling points through arc-length-equal spacing along the B\'ezier curves. RMSE measures the average pointwise deviation between corresponding curve samples, while CD measures the bidirectional nearest-neighbor distance between the two point sets, thereby quantifying their geometric similarity independently of point ordering. Finally, FD measures the minimum coupling cost between the two curves while preserving the ordering of their points, and therefore captures differences in the overall shape and progression of the predicted lane.

 Since the predicted lanes depend on the candidate survival head and the chain confidence head, the number of generated lanes is not deterministic. Besides the geometric accuracy, we evaluate the lane-level detection performance through the confusion matrix metrics: precision, recall and F1-score. This evaluation complements the geometric metrics by measuring not only how accurately a lane is reconstructed when generated, but also whether the model generates the correct set of lanes.

\textbf{Comparisons.} We compare \name~against two other methods. First, a classical baseline obtained by matching the endpoint tangent and second derivative of the previous segment while extending the B\'ezier curve by a fixed length, referred as \textit{Classical}. Then, we compare against \textit{BeyondFormer} \cite{beyondformer}, a fine-tuned autoregressive learning-based method that decodes unimodal geometry and topology given an in-view map encoder 
and an endpoints encoder.


\subsection{Comparison of beyond-view map generation on 3DHD CityScenes dataset subset}


To assess the effectiveness of \name~in beyond-view vectorized map generation, we evaluate its geometric accuracy against the other methods. The evaluation includes average prediction error (Table~\ref{tab:quantitative}) and error breakdown along the autoregressive prediction (Table~\ref{tab:steps}).

Table~\ref{tab:quantitative} reports the mean and standard deviation of the geometric errors expressed in meters. Overall, \name~outperforms the  others in geometric accuracy, reducing RMSE by $5.76$m compared to the classical method and $4.81$m compared to BeyondFormer.

Table~\ref{tab:steps} further details the RMSE along the autoregressive prediction. The complete prediction covers approximately $100$~m, we show results for the ranges $[0, 25]$m, $[25, 50]$m, $[50, 75]$m and $[75, 100]$m. All the three methods exhibit increasing errors with prediction horizon, reflecting the accumulated geometric deviations as each step is conditioned by previously generated predictions. This degradation is more pronounced for the classical baseline and BeyondFormer, whereas \name~exhibits a smaller increase in error, suggesting greater robustness to error propagation during autoregressive generation. Notably, \name~accumulates below $1$m error in the first $50$m of prediction.


\begin{table}[!t]
\centering
\caption{\name~quantitative evaluation}
\label{tab:quantitative}
\setlength{\tabcolsep}{2.5pt} 
\begin{tabular}{lccc}
\toprule
 & RMSE (m) $\downarrow$ & CD (m) $\downarrow$ & FD (m) $\downarrow$ \\
\midrule
Classical & $8.78 \pm 2.16$ & $12.23 \pm 4.97$ & $10.80 \pm 2.79$\\
BeyondFormer & $7.83 \pm 3.66$ & $7.08 \pm 4.94$ & $7.48 \pm 2.95$\\
\noalign{\vskip 3pt}
\hdashline
\noalign{\vskip 3pt}
\name  & $\mathbf{3.02 \pm 2.44}$ & $\mathbf{4.68 \pm 4.70}$ & $\mathbf{2.94 \pm  2.65}$\\
\bottomrule
\end{tabular}
\end{table}

\begin{table}[t]
\centering
\caption{RMSE over autoregressive prediction (m) $\downarrow$}
\label{tab:steps}
\setlength{\tabcolsep}{2pt} 
\begin{tabular}{lcccc}
\toprule
& $[0, 25]$m & $[25, 50]$m  & $[50, 75]$m & $[75, 100]$m\\
\midrule
Classical  & $3.22 \pm 0.64$ & $8.12 \pm 1.52$ & $10.17 \pm 7.53$ & $12.72 \pm 3.75$\\
BeyondFormer & $5.90 \pm 1.98$ & $6.34 \pm 2.34$ & $7.34 \pm 4.28$ & $9.06 \pm 6.89$\\
\noalign{\vskip 3pt}
\hdashline
\noalign{\vskip 3pt}
\name  & $\mathbf{0.66 \pm 0.19}$ & $\mathbf{0.82 \pm 0.46}$ & $\mathbf{1.06 \pm 0.62}$ & $\mathbf{3.77 \pm 3.07}$\\
\bottomrule
\end{tabular}
\end{table}

\begin{figure*}
    \centering
    \includegraphics[width=\linewidth]{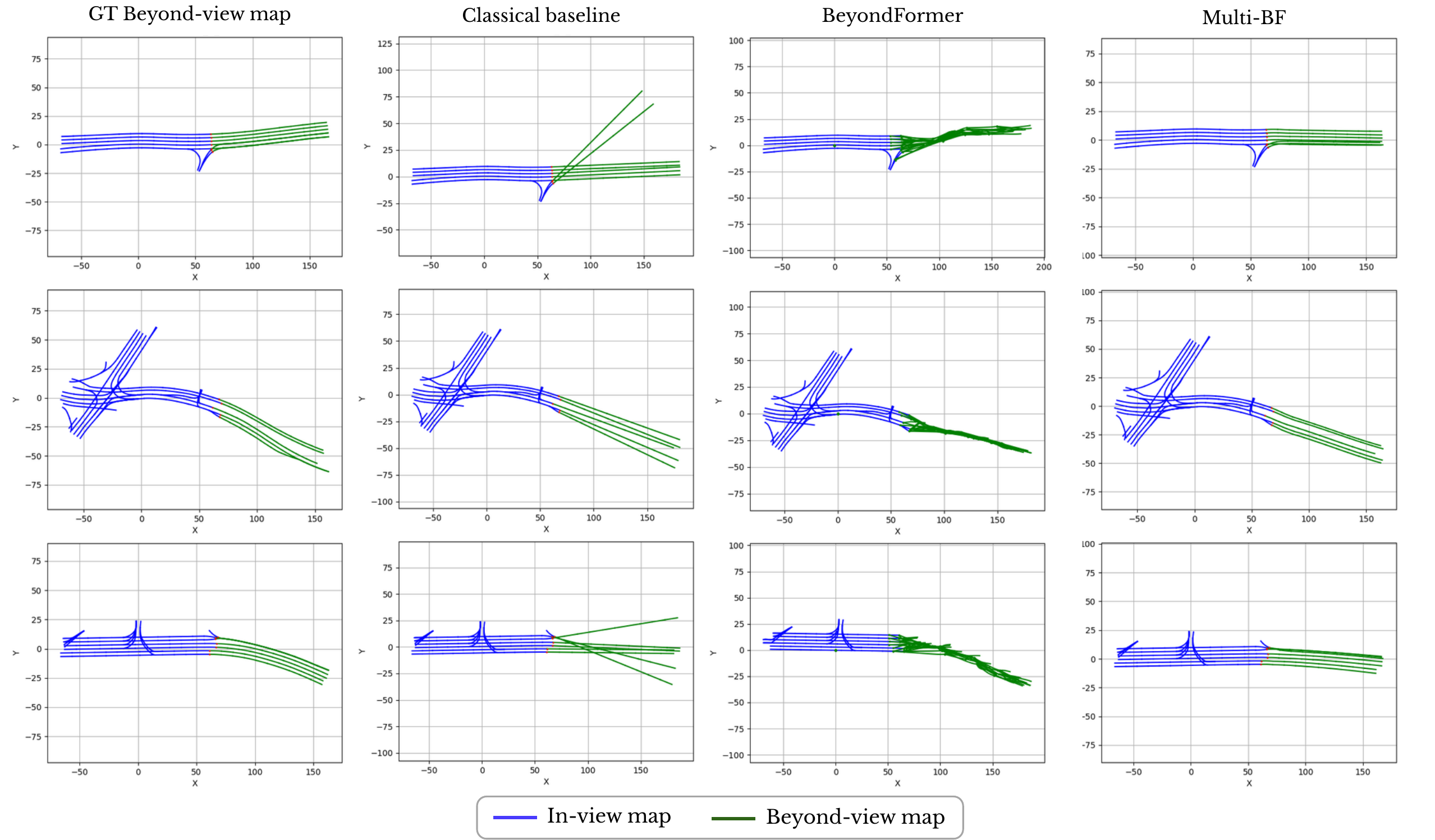}
    \caption{Qualitative results on 3DHD CityScenes dataset subset. Comparison results against the classical baseline and BeyondFormer are shown in independent columns.}
    \label{fig:results}
\end{figure*}

To complement the quantitative evaluation, we present a qualitative comparison between GT samples, \name~predictions, and those obtained using the two baseline methods in Fig.~\ref{fig:results}. \name~exhibits the closest outputs to the GT Beyond-view maps, capturing lane direction and distribution in most cases. The classical baseline struggles to generate feasible continuations and does not capture changes in direction or curves. On the contrary, BeyondFormer captures overall road direction but fails to produce feasible spaced lanes. 

\subsection{Evaluation on the complete 3DHD CityScenes dataset}

\begin{figure}
    \centering
    \includegraphics[width=\columnwidth]{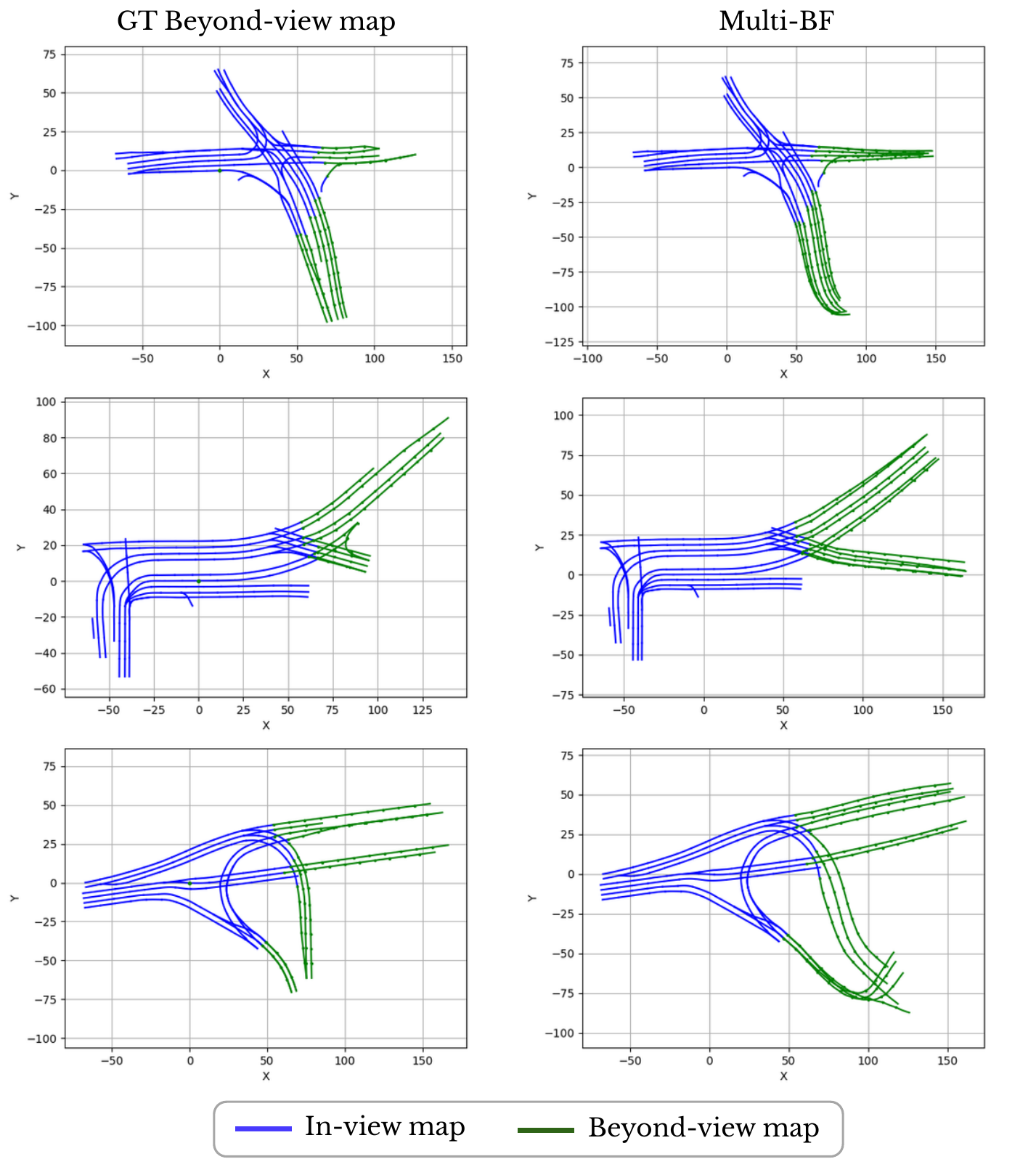}
    \caption{Qualitative results on complete 3DHD CityScenes dataset.}
    \label{fig:results_complete}
\end{figure}

\begin{table*}
\centering
\caption{Quantitative evaluation on complete 3DHD CityScenes and nuScenes datasets}
\label{tab:3dhd_complete}
\begin{tabular}{lcccccc}
\toprule
 & RMSE (m) $\downarrow$ & CD (m) $\downarrow$ & FD (m) $\downarrow$ & Precision $\uparrow$ & Recall $\uparrow$ & F1-score $\uparrow$ \\
\midrule
Subset 3DHD CityScenes & $\mathbf{3.02 \pm 2.44}$ & $\mathbf{4.68 \pm 4.70}$ & $\mathbf{2.94 \pm  2.65}$ & $0.7862$ & $\mathbf{1}$ & $0.8803$\\
Complete 3DHD CityScenes & $4.71 \pm 4.45$ & $5.48 \pm 6.07$ & $3.68 \pm 3.65$ & $0.7581$ & $\mathbf{1}$ & $0.8624$\\
\noalign{\vskip 3pt}
\hdashline
\noalign{\vskip 3pt}
nuScenes & $4.90 \pm 4.31$ & $5.57 \pm 5.00$ & $4.03 \pm 3.24$ & $\mathbf{0.8059}$ & $\mathbf{1}$ & $\mathbf{0.8925}$\\
\bottomrule
\end{tabular}
\end{table*}

To further assess the applicability of \name~under more diverse and challenging urban driving conditions, we train and evaluate the model on the complete 3DHD CityScenes dataset~\cite{plachetka20223dhd}. Unlike the simplified subset used in the preceding experiments, the complete dataset encompasses a broader range of road geometries and topological configurations, including complex intersections and roundabouts. 
A qualitative comparison of GT samples and predictions is provided in Fig.~\ref{fig:results_complete}. These results show complex intersections with multiple lanes and curves. \name~is able to accurately predict the road direction and layout. Although the predictions diverge in the longer distances, we can observe accurate lane prediction in the short horizon.

Table~\ref{tab:3dhd_complete} reports average quantitative results on the complete test partition and Table~\ref{tab:steps_complete} reports per-step RMSE. We observe an increase in geometric errors compared to the simplified subset, caused by the increase in complexity of the road layouts. However, it is worth noting that RMSE remains below $1.5$m error in the first $50$m of prediction.


\begin{table}[t]
\centering
\caption{RMSE over autoregressive prediction (m) $\downarrow$ on complete 3DHD CityScenes and nuScenes datasets}
\label{tab:steps_complete}
\setlength{\tabcolsep}{2pt} 
\begin{tabular}{lcccc}
\toprule
& $[0, 25]$m & $[25, 50]$m  & $[50, 75]$m & $[75, 100]$m\\
\midrule
Subset & $\mathbf{0.66 \pm 0.19}$ & $\mathbf{0.82 \pm 0.46}$ & $\mathbf{1.06 \pm 0.62}$ & $\mathbf{3.77 \pm 3.07}$\\
Complete & $1.47 \pm 0.42$ & $1.49 \pm 0.90$ & $1.94 \pm 1.93$ & $5.86 \pm 5.83$\\
\noalign{\vskip 3pt}
\hdashline
\noalign{\vskip 3pt}
nuScenes & $1.42 \pm 0.45$ & $1.79 \pm 1.38$ & $2.41 \pm 2.84$ & $5.98 \pm 5.62$\\
\bottomrule
\end{tabular}
\end{table}

\subsection{Evaluation on nuScenes dataset}

To evaluate the generalization capability of the proposed model, we run inference on nuScenes dataset using the model pretrained on the complete 3DHD CityScenes dataset without any additional training or fine-tuning on the target dataset. Average quantitative results and per-step RMSE are reported in Table~\ref{tab:3dhd_complete} and Table~\ref{tab:steps_complete}, respectively. A slight increase of average geometric errors for nuScenes dataset is observed compared to the training set. Regarding lane detection classification, nuScenes dataset achieves the highest precision and F1-score, meaning that the model generates less spurious predictions for the tested scenes. Table~\ref{tab:steps_complete} also shows lower average RMSE error for the range $[0, 25]$m compared to the training dataset. 
These results demonstrate the model ability to generalize to previously unseen data from geographically distinct regions across different continents.

\subsection{Method analysis}

We carry out some ablation studies on the subset dataset to determine the contribution of the different components of the architecture, the sensitivity analysis on relevant hyperparameters and its robustness against different noise types.

\subsubsection{Ablation study on the geometry loss}

To assess the contribution of each component of the geometry loss, we conduct an ablation study in which the loss terms are introduced incrementally, shown in Table~\ref{tab:ablation}. All other aspects of the training and inference pipeline are kept fixed to isolate the effect of the geometric loss configuration. We begin with the vector regression loss, $\mathcal{L}_{\mathrm{vec}}$, as the baseline objective, and progressively incorporate the curvature, direction, and tangent terms. 
The method including the four losses obtains the lowest RMSE and FD, while close to lowest CD. Regarding candidate selection, all configurations achieve a precision of $78.62\%$ a recall of $100\%$ and a F1-score of $0.8803$, reflecting their ability to retain candidates consistent with the ground-truth map while rejecting most incorrect continuations. This analysis demonstrates that the additional geometric constraints improve the geometric accuracy of the generated road continuations.


\begin{table}[h]
\centering
\caption{Ablation study on geometry loss}
\label{tab:ablation}
\begin{tabular}{lccc}
\toprule
 & RMSE (m) $\downarrow$ & CD (m) $\downarrow$ & FD (m) $\downarrow$ \\
\midrule
$\mathcal{L}_{\mathrm{vec}}$ & $3.21 \pm 2.83$ & $4.95 \pm 5.54$ & $3.15 \pm 3.14$\\
$+\mathcal{L}_{\mathrm{curv}}$ & $3.45 \pm 2.46$ & $4.80 \pm 5.21$ & $3.11 \pm 2.99$\\
$+\mathcal{L}_{\mathrm{dir}}$ & $3.14 \pm 2.43$ & $\mathbf{4.61 \pm 4.75}$ & $2.98 \pm 2.69$\\
$+\mathcal{L}_{\mathrm{tg}}$  & $\mathbf{3.02 \pm 2.44}$ & $4.68 \pm 4.70$ & $\mathbf{2.94 \pm  2.65}$\\
\bottomrule
\end{tabular}
\end{table}

\subsubsection{Sensitivity on Chain confidence threshold}

\begin{table}[h]
\centering
\caption{Sensitivity on $\theta$}
\label{tab:sensitivity_th}
\begin{tabular}{lccc}
\toprule
$\theta$ &  Precision $\uparrow$ & Recall $\uparrow$ & F1-score $\uparrow$ \\
\midrule
$0.1$ & $0.2110$ & $\mathbf{1}$ & $0.3484$\\
$0.3$ & $0.6853$ & $\mathbf{1}$ & $0.8132$\\
$0.5$ & $0.7804$ & $\mathbf{1}$ & $0.8766$\\
$0.7$ & $0.7832$ & $\mathbf{1}$ & $0.8784$\\
$0.95$  & $\mathbf{0.7862}$ & $\mathbf{1}$ & $\mathbf{0.8803}$\\
$0.99$  & $\mathbf{0.7862}$ & $\mathbf{1}$ & $\mathbf{0.8803}$\\
\bottomrule
\end{tabular}
\end{table}

\begin{table*}
\centering
\caption{Quantitative evaluation on perturbations}
\label{tab:3dhd_noise}
\begin{tabular}{llcccccc}
\toprule
Perturbation & Severity & RMSE (m) $\downarrow$ & CD (m) $\downarrow$ & FD (m) $\downarrow$ & Precision $\uparrow$ & Recall $\uparrow$ & F1-score $\uparrow$ \\
\midrule
\multirow{3}{*}{Coordinates} & Low  & $3.05 \pm 2.42$ & $4.75 \pm 4.67$ & $2.97 \pm 2.63$ & $0.7862$  & $1$ & $0.8803$\\
                            & Medium  & $3.12 \pm 2.33$ & $4.92 \pm 4.46$ & $3.07 \pm 2.51$ & $0.7862$ & $1$ & $0.8803$\\
                            & High  & $3.17 \pm 2.31$ & $5.04 \pm 4.43$ & $3.14 \pm 2.49$ & $0.7862$ & $1$ & $0.8803$\\
\midrule
\multirow{3}{*}{Duplicate} & Low  & $3.24 \pm 2.55$ & $5.07 \pm 5.08$ & $3.18 \pm 2.86$ & $0.7714$ & $1$ & $0.8709$\\
                            & Medium  & $3.44 \pm 2.47$ & $5.44 \pm 4.95$ & $3.37 \pm 2.76$ & $0.7527$ & $1$ & $0.8589$\\
                            & High  & $3.55 \pm 2.48$ & $5.57 \pm 4.98$ & $3.49 \pm 2.81$ & $0.7173$ & $1$ & $0.8354$\\
\midrule
\multirow{3}{*}{Missing} & Low  & $3.34 \pm 4.41$ & $4.65 \pm 5.45$ & $2.91 \pm 3.02$ & $0.7409$ & $1$ & $0.8512$\\
                            & Medium  & $3.84 \pm 6.48$ & $5.22 \pm 8.39$ & $3.22 \pm 4.56$ & $0.7284$ & $0.9967$ & $0.8417$\\
                            & High  & $5.61 \pm 11.50$ & $7.15 \pm 14.95$ & $4.20 \pm 8.02$ & $0.6818$ & $0.9794$ & $0.8039$\\
\bottomrule
\end{tabular}
\end{table*}

\begin{figure*}[h]
    \centering
    \includegraphics[width=\linewidth]{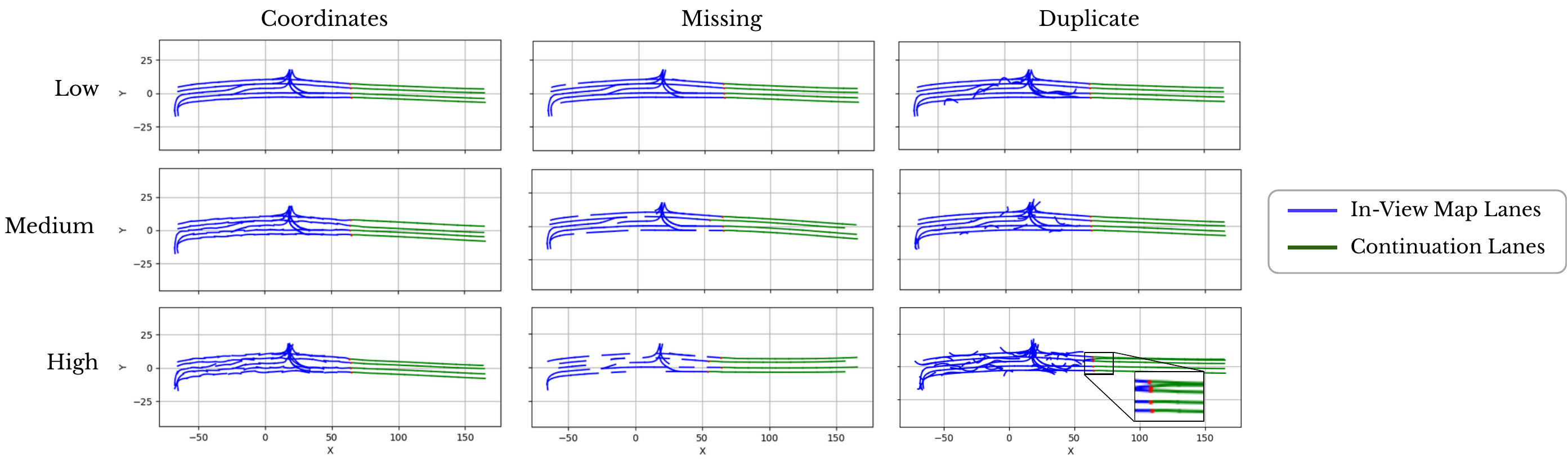}
    \caption{Impact of perturbations on prediction.}
    \label{fig:perturbations}
\end{figure*}

The chain confidence head assigns a confidence score to each predicted map continuation, enabling the model to distinguish plausible chains from incorrect predictions. To investigate the effect of this selection mechanism, we conduct a sensitivity analysis by varying the confidence threshold $\theta$ used to accept or reject predicted chains at inference time, while keeping the trained model and all other inference settings fixed. For each threshold, we evaluate chain-level precision, recall and F1-score to characterize the trade-off between retaining valid continuations and accepting spurious ones. Table~\ref{tab:sensitivity_th} shows that lower thresholds maintain all valid continuations but accept more spurious predictions which has a negative impact on precision. Higher thresholds still maintain all valid continuations while accepting less incorrect ones. Therefore, $0.95$ was chosen as value for $\theta$.


\subsubsection{Robustness evaluation under controlled input perturbations}

To evaluate the robustness of \name~against imperfections in the in-view vectorized map, we conduct experiments under three types of controlled input perturbations on the subset dataset: coordinate noise, missing lanes, and duplicate lanes. These perturbations simulate potential inaccuracies in the input map representation \cite{li2026fragments} and allow us to investigate their impact on beyond-view map generation and candidate selection.

For coordinate noise, we perturb the point coordinates of the input map by adding zero-mean Gaussian noise with standard deviation $\sigma$. We evaluate multiple noise levels to characterize how the increase of geometric uncertainty in the observed map affects the accuracy of the predicted continuations, namely low, medium and high severity which correspond to $\sigma$ values of $0.1$m, $0.3$, and $0.5$m. For missing lanes, we randomly remove a fraction $f_{\mathrm{miss}}$ of the input lanes, simulating incomplete map observations. The evaluation is performed for three severity levels that correspond to $f_{\mathrm{miss}}$ values of $5\%$, $10\%$ and $20\%$. Conversely, for duplicate lanes, we introduce additional variations of existing lanes according to a duplication fraction $f_{\mathrm{dup}}$ and a standard deviation for the duplicated points $\sigma$, simulating redundant map elements. We vary the corresponding noise fraction $f_{\mathrm{dup}}$ based on the severity with values of $10\%$, $20\%$ and $40\%$ keeping $\sigma$ to $2$m. The input perturbations applied to a sample are shown in Fig.~\ref{fig:perturbations}.

In Table~\ref{tab:3dhd_noise}, we evaluate the resulting predictions using the geometric metrics reported in the main experiments, and the lane detection performance to determine whether input perturbations affect not only the geometric accuracy of the generated continuations but also the model's ability to distinguish valid predictions from spurious ones. Among the evaluated perturbations, coordinate perturbations have the least impact on performance: even at high severity, the geometric errors increase only slightly, while lane detection metrics remain unchanged. In contrast, missing lanes have the greatest impact on geometric accuracy and its variability, particularly at high severity. Given the decrease in recall, we can attribute this degradation to the removal of lanes at the frontier, which may prevent the model from predicting entire lanes. Duplicate lanes has a medium impact, whose most challenging situation comes from the duplication of frontier lanes, therefore generating two chains for a single GT one (shown in Fig.~\ref{fig:perturbations}, high severity). Overall, these results demonstrate that the proposed method exhibits a degree of robustness against input perturbations, maintaining relatively stable performance under low and medium perturbation levels, although its accuracy degrades more substantially under severe missing-data conditions.



\subsection{Real-time Evaluation}

Inference results are measured in a NVIDIA GeForce RTX 4060 GPU with batch size 1. Peak GPU memory consumption during inference is $171.47$MB  and average inference time is $43.81 \pm 2.06$ms, showing the real-time potential of the method.

\section{Conclusions}
\label{sec:conclusion}

\name~is an autoregressive framework for vectorized map continuation prediction based on an encoder-decoder architecture consisting in a hierarchical context decoder and a multi-head decoder that generates multiple confidence-aware map continuation candidates in an autoregressive manner. Thanks to the B\'ezier curve vectorization and the anchored generation, our model achieves high accuracy and long-range prediction in the beyond-view area.
Extensive experiments show that the proposed method can precisely predict map continuations in both 3DHD CityScenes and nuScenes datasets. While \name~improves structural reasoning and topology, performance remains bounded by the uncertainty of road continuation in the longer ranges. To overcome this issue, we aim to introduce SD maps of the beyond-view region to guide the generation process. Additionally, to further improve the topology awareness, we aim to explore further architectures such as Graph Neural Networks that explicitly model the relations between lane segments.


\bibliographystyle{plain}
\bibliography{root}

\end{document}